\documentclass[pdflatex,sn-mathphys-num]{sn-jnl}

\usepackage{graphicx}%
\usepackage{multirow}%
\usepackage{amsmath,amssymb,amsfonts}%
\usepackage{amsthm}%
\usepackage{mathrsfs}%
\usepackage[title]{appendix}%
\usepackage{xcolor}%
\usepackage{textcomp}%
\usepackage{manyfoot}%
\usepackage{booktabs}%
\usepackage{algorithm}%
\usepackage{algorithmicx}%
\usepackage{algpseudocode}%
\usepackage{listings}%
\usepackage{pifont}%
\usepackage{subcaption}%
\renewcommand{\orcidlogo}{\raisebox{-0.15ex}{\includegraphics[height=1.6ex]{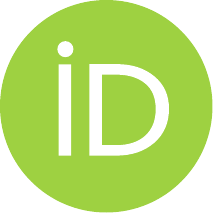}}}
\usepackage{hyperref}

\theoremstyle{thmstyleone}%
\theoremstyle{thmstyletwo}%

\theoremstyle{thmstylethree}%

\begin{document}
\setlength{\abovedisplayskip}{5pt plus 2pt minus 3pt}
\setlength{\belowdisplayskip}{5pt plus 2pt minus 3pt}
\setlength{\abovedisplayshortskip}{2pt plus 1pt minus 1pt}
\setlength{\belowdisplayshortskip}{2pt plus 1pt minus 1pt}

\title[Adaptive-$\mu$ FL-LSTM for IoT Intrusion Detection]{An Adaptive Proximal Federated LSTM Framework for Intrusion Detection in IoT Wireless Sensor Networks}

\author*[1]{\fnm{Thi My Binh} \sur{Nguyen} \orcid{0000-0002-6573-4641}}\email{binhntm@haui.edu.vn}
\author[1]{\fnm{Dam} \sur{Khac Quang Anh}}\email{damkhacquanganh.dhk17@st.haui.edu.vn}
\author[1]{\fnm{Vu} \sur{Xuan Hung}}\email{2024602848.dhk19@st.haui.edu.vn}
\author[1]{\fnm{Hoang} \sur{Tan Minh}}\email{hgtfhjii.dhk19@st.haui.edu.vn}
\author[2]{\fnm{Le} \sur{Anh Dung}}\email{ladung@hnue.edu.vn} 
\author[3]{\fnm{Nguyen} \sur{Nhu Son}}\email{nnson@ioit.ac.vn} 
\author[4]{\fnm{Ho Viet} \sur{Duc Luong}}
\email{luonghvd@soict.hust.edu.vn}

\affil[1]{\orgname{Hanoi University of Industry}, \orgaddress{\city{Hanoi}, \country{Vietnam}}}
\affil[2]{\orgname{Hanoi University of Education}, \orgaddress{\city{Hanoi}, \country{Vietnam}}}
\affil[3]{\orgname{Institute of Information Technology, Vietnam Academy of Science and Technology}, \orgaddress{\city{Hanoi}, \country{Vietnam}}}
\affil[4]{\orgname{Hanoi University of Science and Technology}, \orgaddress{\city{Hanoi}, \country{Vietnam}}}

\abstract{
Wireless Sensor Networks and the Internet of Things are increasingly vulnerable to routing attacks. Federated Learning (FL) enables collaborative training of intrusion detection models without sharing raw data; however, non-independent and non-identically distributed (Non-IID) data across edge devices can lead to weight divergence (client drift), degrading global convergence. This paper presents an FL-based intrusion detection system that integrates FL-LSTM with an adaptive proximal penalty coefficient mechanism (Adaptive-$\mu$). This Adaptive-$\mu$ mechanism dynamically adjusts the regularization strength according to client weight divergence. In addition, local SMOTE is applied at each edge node to address class imbalance while preserving data privacy. Experimental results on the WSN-DS dataset demonstrate that the Adaptive-$\mu$ FL-LSTM framework achieves the highest F1-Score among the evaluated FL baselines while maintaining stable performance across independent runs under extreme Non-IID conditions ($\alpha=0.1$), reaching an F1-Score of $74.10\%$ under $K=10$ and maintaining $58.09\%$ under the more challenging $K=50$ setting.
}


\maketitle

\section{Introduction}
\label{sec:intro}
The rapid growth of the Internet of Things (IoT) has accelerated the deployment of Wireless Sensor Networks (WSNs) in applications such as smart cities, industrial monitoring, healthcare, and environmental surveillance \cite{akyildiz2002,binh2024efficient,luong2025mobile}. However, the limited computation, memory, energy, and communication resources of sensor nodes make WSNs particularly vulnerable to routing-layer attacks, including Blackhole, Grayhole, Flooding, and Scheduling attacks, which threaten network reliability and data integrity \cite{binh2020efficient,binh2025cluster,anwar2025federated}. Consequently, efficient and lightweight intrusion detection systems (IDSs) are essential for securing IoT-enabled WSNs.

Traditional IDSs typically rely on centralized learning, requiring distributed traffic data to be transmitted to a central server for model training. Although effective, such approaches incur substantial communication overhead and increase the risk of privacy leakage, making them unsuitable for large-scale resource-constrained WSNs \cite{zhang2018}. Federated Learning (FL) addresses these limitations by enabling collaborative model training while keeping raw data on local devices \cite{mcmahan,mothukuri,vyas}. Nevertheless, FL-based IDSs still face significant challenges in practical IoT-WSNs. The heterogeneous and Non-IID nature of network traffic causes local models to diverge during training, resulting in client drift and degraded global convergence \cite{li2020, thi2026maximizing}. Although FedProx mitigates this issue through proximal regularization, its fixed proximal coefficient cannot adapt to varying levels of statistical heterogeneity across communication rounds. Furthermore, severe class imbalance in WSN intrusion datasets often biases model learning toward majority classes, reducing the detection performance for minority attacks.

To overcome these limitations, this paper proposes an Adaptive Proximal Federated LSTM framework for intrusion detection in IoT-WSNs. The proposed framework employs an LSTM classifier to capture temporal characteristics of network traffic and introduces an adaptive proximal regularization mechanism that dynamically adjusts the proximal coefficient according to client model divergence, thereby improving convergence stability under highly heterogeneous data distributions. In addition, Local SMOTE is performed independently at each client to alleviate class imbalance without compromising data privacy.

The main contributions of this work are summarized as follows:

\begin{itemize}
\item Propose an adaptive proximal federated optimization strategy that dynamically adjusts the proximal coefficient to mitigate client drift under highly Non-IID data distributions.
\item Integrate the adaptive optimization with an LSTM-based IDS and Local SMOTE to improve intrusion detection while preserving data privacy.
\item Validate the proposed framework on the WSN-DS dataset under multiple Non-IID Dirichlet partition settings, demonstrating superior detection accuracy, faster convergence, and more stable training than existing federated learning baselines.
\end{itemize}

\section{Related Works}
\label{sec:related}
Recent advances in intrusion detection systems have increasingly shifted from traditional machine learning toward deep learning because of its superior capability in automatically extracting complex traffic features. The authors in \cite{dl_ids2} provided a comprehensive comparison of deep learning techniques for cybersecurity, showing that convolutional and recurrent neural networks consistently outperform conventional machine learning algorithms. Yin et al.\cite{yin} further demonstrated that recurrent neural networks achieve higher intrusion detection accuracy by effectively modeling sequential network traffic. Among recurrent architectures, Long Short-Term Memory (LSTM) networks have become particularly attractive owing to their memory gating mechanism, which enables effective learning of long-term temporal dependencies in network flows. Consequently, LSTM-based IDSs have been widely adopted for IoT and wireless sensor networks, achieving promising detection performance under various attack scenarios \cite{khan_fedlstm,anwar2025federated}. Nevertheless, these deep learning models are predominantly trained in centralized environments, requiring raw traffic data to be collected at a central server. Such a paradigm introduces substantial communication overhead and raises privacy concerns, especially in large-scale IoT deployments with resource-constrained edge devices \cite{zhang2018}.

FL has emerged as a promising solution to address these limitations by enabling collaborative model training while preserving data locality \cite{mcmahan}. Instead of exchanging raw traffic data, participating clients only transmit model updates, significantly improving privacy preservation and communication efficiency. Motivated by these advantages, several FL-based IDS frameworks have been proposed. In \cite{zhao}, the authors developed a multi-task deep neural network for collaborative anomaly detection, whereas Li et al. \cite{li_deepfed} integrated CNN and GRU models to improve intrusion detection in industrial cyber--physical systems. In \cite{rey}, the authors employed federated autoencoders for IoT malware detection, while Khan et al. \cite{khan_fedlstm} and Anwar et al. \cite{anwar2025federated} demonstrated the effectiveness of FL-LSTM models for wireless sensor networks. Although these studies successfully preserve user privacy, they generally assume independent and identically distributed  training data and rely on the standard FedAvg aggregation strategy, whose performance degrades considerably under heterogeneous client distributions.

Handling Non-IID data remains one of the most challenging problems in practical federated IoT environments \cite{li2020,zhang_survey}. Data heterogeneity causes local models to drift toward different optimization directions, leading to slower convergence and reduced global model accuracy. FedProx \cite{fedprox} alleviates this problem by introducing a proximal regularization term that constrains local updates. More sophisticated optimization algorithms, including SCAFFOLD \cite{scaffold}, FedNova \cite{fednova}, and MOON \cite{moon}, have also been proposed to improve optimization under heterogeneous data distributions. However, these methods typically require manually selected hyperparameters, additional control variates, contrastive objectives, or normalization procedures, resulting in increased computational and memory overhead that may not be suitable for resource-constrained WSN devices. Furthermore, increasing the number of local training epochs to reduce communication frequency often aggravates Client Drift \cite{niknam}. Existing FL-based IDS studies also pay limited attention to the severe class imbalance commonly observed in WSN intrusion datasets, which degrades the detection performance for minority attack categories.

In summary, existing studies have made significant progress in applying deep learning and federated learning to intrusion detection. However, few works simultaneously exploit temporal traffic modeling using LSTM, adaptive mitigation of Client Drift under severe Non-IID conditions, and privacy-preserving local class balancing within a unified federated framework. This gap motivates the proposed Adaptive-$\mu$ FL-LSTM framework, which integrates adaptive proximal optimization with LSTM-based intrusion detection and Local SMOTE to achieve more robust, communication-efficient, and privacy-preserving intrusion detection for IoT wireless sensor networks.

\section{Problem formulation and Methodology}
\label{sec:method}
\subsection{Problem Formulation}

Consider an IoT-enabled WSN consisting of a central server and $K$ distributed edge sensor nodes (clients), denoted by
$\mathcal{N}=\{1,2,\ldots,K\}$. Each client $k\in\mathcal{N}$ stores a private local dataset
$\mathcal{D}_k=\{(x_i,y_i)\}_{i=1}^{n_k}$,
where $x_i\in\mathbb{R}^{d}$ represents the extracted network traffic features from the WSN-DS dataset, and
$y_i\in\{0,\ldots,C-1\}$ denotes the corresponding intrusion label. Owing to the geographically distributed deployment of sensor nodes and localized attack behaviors, the local datasets are generally heterogeneous and follow non-independent and identically distributed (Non-IID) characteristics. Moreover, the class distribution is typically imbalanced, where normal traffic dominates minority attack classes.

To preserve data privacy, raw traffic data remain on local clients throughout the training process, while only model parameters are exchanged with the central server. Let $w\in\mathbb{R}^{M}$ denote the global model parameters. The objective of FL is to collaboratively learn a global intrusion detection model by minimizing the weighted empirical risk over all participating clients:
\begin{equation}
\min_{w} F(w)
=
\sum_{k=1}^{K}
\frac{n_k}{N}
F_k(w),
\label{eq:global_objective}
\end{equation}
where
\begin{equation}
F_k(w)
=
\frac{1}{n_k}
\sum_{(x_i,y_i)\in\mathcal{D}_k}
\ell(w;x_i,y_i),
\label{eq:local_objective}
\end{equation}

$N=\sum_{k=1}^{K}n_k$ denotes the total number of training samples across all clients, and $\ell(\cdot)$ represents the multi-class cross-entropy loss.

Although FL eliminates the need to centralize raw data, its deployment in IoT-WSNs remains challenging. First, statistical heterogeneity among clients causes local optimization trajectories to diverge, leading to the well-known client drift problem that slows convergence and degrades the global model. Second, increasing the number of local training epochs is desirable for reducing communication overhead but further exacerbates model divergence under severe Non-IID settings. Finally, the highly imbalanced distribution of intrusion classes limits the model's ability to accurately recognize minority attacks. Therefore, an effective federated intrusion detection framework should simultaneously achieve three objectives: (i) preserving data privacy by keeping traffic data local, (ii) reducing communication cost through efficient local training, and (iii) maintaining robust convergence and high detection performance under heterogeneous and imbalanced data distributions. The proposed methodology addressing these challenges is presented in the following subsection.
\subsection{Methodology} 
The proposed framework integrates Local SMOTE, an LSTM-based intrusion detection model, and an adaptive proximal federated optimization strategy into a unified privacy-preserving learning framework. At each communication round, every client first balances its local training data using Local SMOTE, then trains an LSTM classifier with an adaptive proximal objective. Only model parameters are transmitted to the central server for aggregation, while all raw traffic data remain on local devices.

\subsubsection{Adaptive Proximal Federated Optimization}
Let $w^{t-1}$ denote the global model broadcast by the server at the beginning of communication round $t$. Each client initializes its local model with $w^{t-1}$ and minimizes the adaptive proximal objective

\begin{equation}
\min_{w}
\;
F_k(w)
+
\frac{\mu^{t}}{2}
\left\|
w-w^{t-1}
\right\|_2^2,
\label{eq:adaptive_objective}
\end{equation}

where $F_k(w)$ denotes the empirical cross-entropy loss over the balanced local dataset and $\mu^{t}$ is the global proximal coefficient shared by all participating clients during communication round $t$.

After completing $E$ local epochs, client $k$ uploads its updated model parameters $w_k^t$ together with its balanced sample size $n_k'$ to the server. The server aggregates the received local models using weighted averaging,

\begin{equation}
w^{t}
=
\sum_{k=1}^{K}
\frac{n_k'}{N'}
w_k^{t},
\label{eq:aggregation}
\end{equation}

where $N'=\sum_{k=1}^{K}n_k'$.

To determine the proximal coefficient for the next communication round, the server estimates the weighted average model divergence,

\begin{equation}
D^{t}
=
\sum_{k=1}^{K}
\frac{n_k'}{N'}
\left\|
w_k^{t}
-
w^{t-1}
\right\|_2 ,
\label{eq:divergence}
\end{equation}

which measures the average deviation of local models from the global model distributed at the beginning of round $t$.

The divergence is then mapped to the proximal coefficient through a bounded sigmoid function,

\begin{equation}
\mu^{t+1}
=
\mu_{\min}
+
\frac{\mu_{\max}-\mu_{\min}}
{1+\exp
\!\left[
-k_{\mathrm{slope}}
(D^{t}-x_0)
\right]},
\label{eq:adaptive_mu}
\end{equation}

where $\mu_{\min}$ and $\mu_{\max}$ specify the lower and upper bounds of the proximal coefficient, $k_{\mathrm{slope}}$ controls the transition rate, and $x_0$ denotes the sigmoid inflection point. The updated coefficient $\mu^{t+1}$ is subsequently broadcast together with the global model for the next communication round.

The complete optimization procedure is summarized in Algorithm~\ref{alg:adaptive_mu}.

\begin{algorithm}[!t]
\caption{Adaptive Proximal Federated LSTM Training}
\label{alg:adaptive_mu}
\begin{algorithmic}[1]
\Require Communication rounds $T$, client set $\mathcal{N}$, local epochs $E$
\State Initialize global model $w^0$
\State Initialize $\mu^1=\mu_{\max}$

\For{$t=1,\ldots,T$}

    \State Server broadcasts $(w^{t-1},\mu^t)$ to all clients

    \ForAll{clients $k\in\mathcal{N}$ \textbf{in parallel}}

        \State Apply Local SMOTE on $\mathcal{D}_k$

        \State Initialize $w_k \leftarrow w^{t-1}$

        \For{$e=1,\ldots,E$}
            \State Update $w_k$ by minimizing Eq.~(\ref{eq:adaptive_objective})
        \EndFor

        \State Upload $(w_k^t,n_k')$ to server

    \EndFor

    \State Aggregate global model using Eq.~(\ref{eq:aggregation})

    \State Compute model divergence $D^t$ using Eq.~(\ref{eq:divergence})

    \State Update proximal coefficient $\mu^{t+1}$ using Eq.~(\ref{eq:adaptive_mu})

\EndFor
\end{algorithmic}
\end{algorithm}

\subsubsection{LSTM-Based Intrusion Detection Model}

Each client employs the same lightweight LSTM classifier for local intrusion detection. The network consists of three stacked LSTM layers with 128, 64, and 64 hidden units, respectively, followed by a Dropout layer with a rate of 0.2 to alleviate overfitting. A fully connected layer with 64 neurons is used before the final Softmax classifier for five-class attack prediction. Prior to local training, Local SMOTE is applied independently on each client to generate synthetic minority-class samples, thereby alleviating class imbalance while preserving data privacy since no raw traffic data are exchanged throughout the federated learning process.

\section{Empirical results}
\label{sec:experimental_results}
\subsection{Experimental Settings}
\label{subsec:settings}
\subsubsection{Dataset}
Experiments were conducted on the WSN-DS dataset \cite{anwar2025federated}, which is specifically designed for intrusion detection in IoT-enabled wireless sensor networks. The dataset contains one normal traffic class and four routing attack categories, namely Blackhole, Grayhole, Flooding, and Scheduling. To emulate the resource constraints of practical edge devices, only 80,000 samples were used for training and evaluation. The dataset exhibits a highly imbalanced class distribution, with normal traffic accounting for more than 95\% of the samples. Local SMOTE was applied independently at each client to alleviate class imbalance while preserving data privacy.

\subsubsection{Experimental settings}
The proposed Adaptive-Proximal FL-LSTM framework was evaluated under two federated settings with $K=\{10,50\}$ clients. Data heterogeneity was simulated using a Dirichlet distribution with concentration parameter $\alpha=0.1$, representing a highly Non-IID environment. Each experiment was performed for a maximum of $T=100$ communication rounds, where every client executed $E=5$ local training epochs using the Adam optimizer with a learning rate of $10^{-3}$ and a weight decay of $10^{-4}$. Early stopping with a patience of 10 communication rounds was adopted based on the validation F1-score. All experiments were implemented in Python 3.11 using PyTorch 2.x with CUDA acceleration.
\subsection{Experimental results}
\label{subsec:results}

Model performance is evaluated using four standard classification metrics, including Accuracy, Precision, Recall, and F1-score. Because the WSN-DS dataset is highly imbalanced, the F1-score is adopted as the primary evaluation metric since it provides a balanced assessment of minority attack detection. In addition, the False Positive Rate (FPR) is reported because excessive false alarms considerably reduce the practicality of intrusion detection systems deployed in resource-constrained WSNs.

\subsubsection{Effect of local data balancing}

This experiment investigates the effectiveness of different class balancing strategies under a highly heterogeneous federated setting ($\alpha=0.1$) with one local epoch ($E=1$).

\begin{table}[htbp]
\caption{Performance comparison of different class balancing strategies.}
\label{tab:ablation}
\centering
\small
\begin{tabular}{lccc}
\toprule
\textbf{Balancing Strategy} & \textbf{Accuracy (\%)} & \textbf{F1-Score (\%)} & \textbf{FPR (\%)}\\
\midrule
No balancing & 94.92 & 53.59 & 7.76\\
Global class weighting & 92.19 & 34.63 & 15.51\\
Local SMOTE (proposed) & \textbf{93.88} & \textbf{57.41} & \textbf{1.55}\\
\bottomrule
\end{tabular}
\end{table}

\begin{figure}[htbp]
    \centering
    \includegraphics[width=0.65\linewidth]{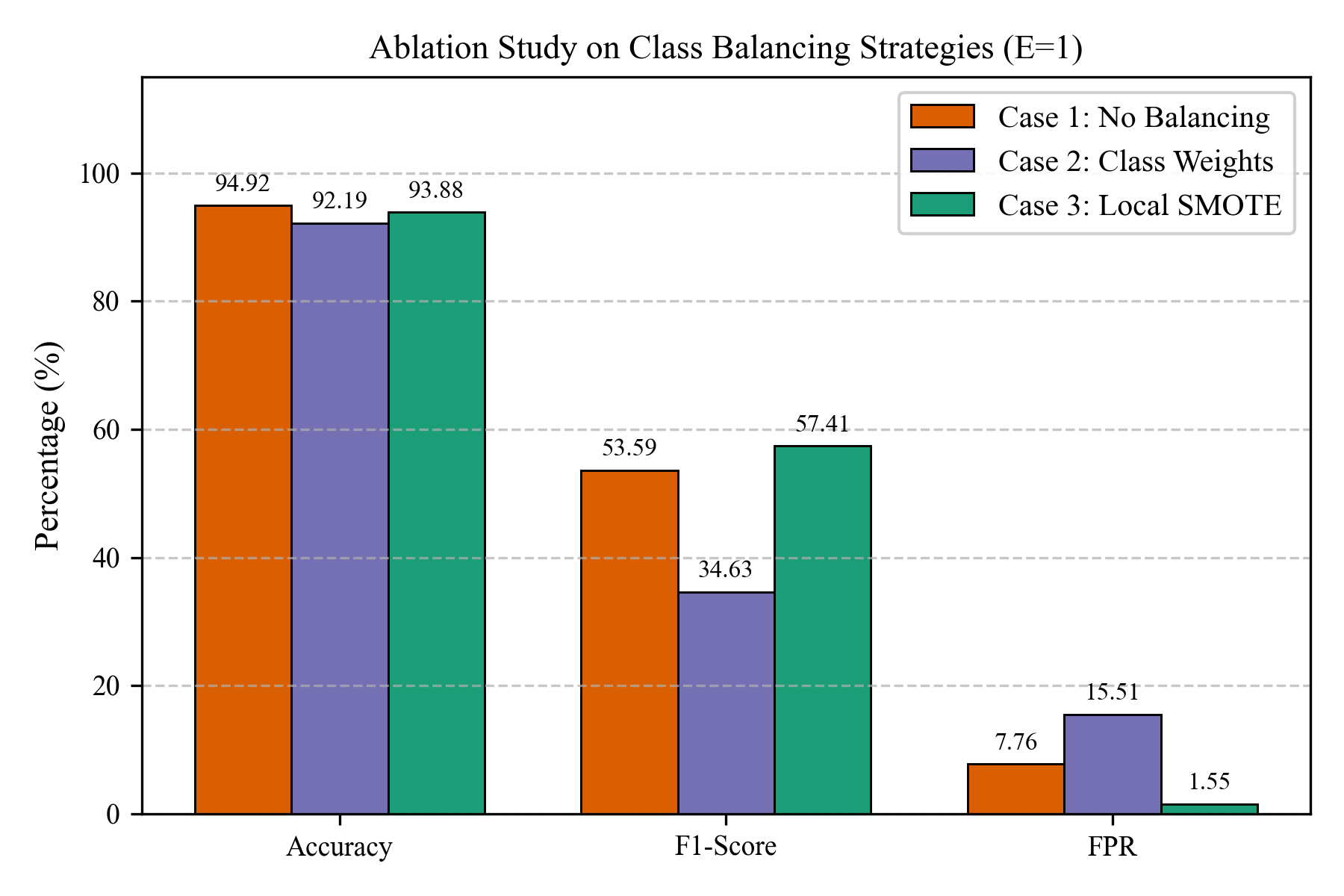}
    \caption{Comparison of different class balancing strategies under Non-IID data ($\alpha=0.1$).}
    \label{fig:ablation_bar}
\end{figure}

Table~\ref{tab:ablation} and Figure~\ref{fig:ablation_bar} compare three local data balancing strategies. Without balancing, the model achieves high overall accuracy but only a moderate F1-score, indicating limited detection capability for minority attack classes. Applying global class weighting further degrades performance, reducing the F1-score to $34.63\%$ while increasing the FPR to $15.51\%$. In contrast, the proposed Local SMOTE strategy achieves the highest F1-score of $57.41\%$ and simultaneously reduces the FPR to only $1.55\%$. These results demonstrate that generating synthetic minority samples independently on each client effectively improves local class distributions while preserving data privacy, leading to more reliable federated intrusion detection under severe Non-IID conditions.

\subsubsection{Effectiveness of the Adaptive-$\mu$ regularization}
\label{subsubsec:results_baselines}

\textbf{Objective:} This experiment evaluates whether the proposed Adaptive-$\mu$ regularization mechanism provides measurable benefits over standard FedAvg and fixed-$\mu$ FedProx baseline configurations under a communication-efficient setting with local epochs $E=5$.

\begin{figure}[htbp]
    \centering
    \includegraphics[width=0.65\textwidth]{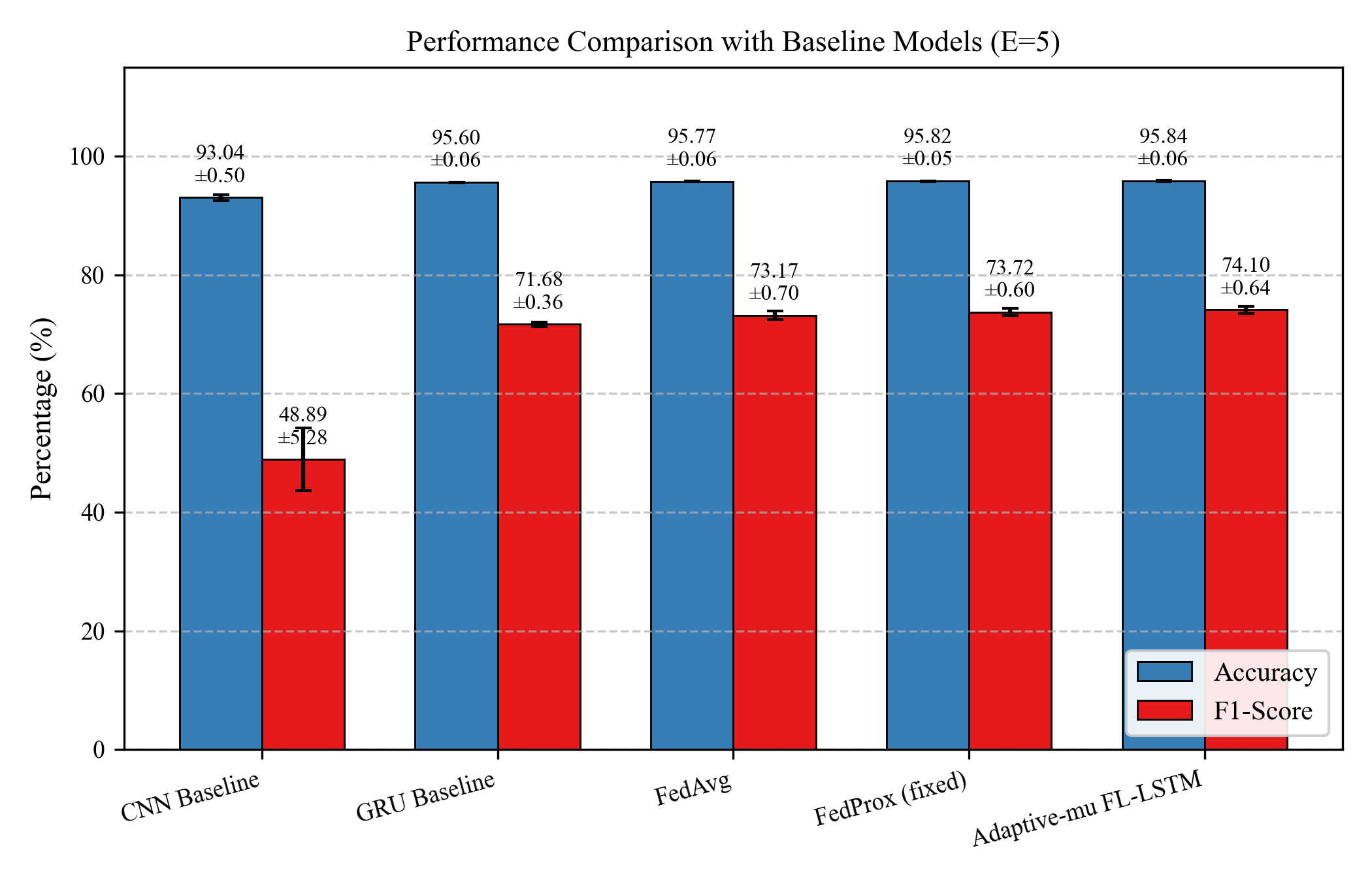}
    \caption{F1-Score comparison between the Adaptive-$\mu$ FL-LSTM model and various baseline models at $E=5$ under Non-IID ($\alpha=0.1$) partitioning with Local SMOTE.}
    \label{fig:baseline_bar}
\end{figure}

\textbf{Results:} Table \ref{tab:e5} details the accuracy, F1-score, and relative gains of the evaluated methods over three independent seeds. Table \ref{tab:per_class} provides a class-specific Recall breakdown under IID and Non-IID settings, while Figure \ref{fig:baseline_bar} visualizes the overall baseline F1-score comparison.

\begin{table}[htpb]
\caption{Results at $E=5$, Local SMOTE, Non-IID $\alpha=0.1$ (mean $\pm$ standard deviation from three independent runs)}\label{tab:e5}
\small
\centering
\begin{tabular}{@{}lccc@{}}
\toprule
Method & Accuracy (\%) & F1-Score (\%) & $\Delta$F1 (vs. $E=1$)\textsuperscript{*} \\
\midrule
CNN Baseline & $93.04 \pm 0.50$ & $48.89 \pm 5.28$ & -8.98 \\
GRU Baseline & $95.60 \pm 0.06$ & $71.68 \pm 0.36$ & +9.72 \\
FL-LSTM Baseline (FedAvg) & $95.77 \pm 0.06$ & $73.17 \pm 0.70$ & +15.31 \\
FL-LSTM + FedProx (fixed $\mu=0.001$) & $95.82 \pm 0.05$ & $73.72 \pm 0.60$ & +15.86 \\
Adaptive-$\mu$ FL-LSTM & $\mathbf{95.84 \pm 0.06}$ & $\mathbf{74.10 \pm 0.64}$ & \textbf{+16.69} \\
\bottomrule
\end{tabular}
\par\smallskip
\small
\textsuperscript{*} The baseline F1-Scores at $E=1$ (using Local SMOTE) for each model are CNN Baseline: 57.87\%, GRU Baseline: 61.96\%, FL-LSTM Baseline: 57.86\%, and Adaptive-$\mu$ FL-LSTM: 57.41\%.
\end{table}

\begin{table}[htpb]
\centering
\caption{Class-specific Recall metrics of the Adaptive-$\mu$ FL-LSTM model under IID and Non-IID ($\alpha=0.1$) configurations.}\label{tab:per_class}
\small
\begin{tabular}{@{}lccc@{}}
\toprule
Traffic Class & IID Recall (\%) & Non-IID Recall (\%) & Difference (\%) \\
\midrule
Normal (Majority) & 97.10 & 97.00 & -0.10 \\
Blackhole (Minority) & 100.00 & 46.00 & -54.00 \\
Flooding (Minority) & 100.00 & 67.20 & -32.80 \\
Grayhole (Minority) & 60.20 & 94.10 & +33.90 \\
Scheduling (Minority) & 90.70 & 89.00 & -1.70 \\
\bottomrule
\end{tabular}
\end{table}

As shown in Table \ref{tab:e5}, the recurrent architectures (GRU and LSTM) significantly outperform the CNN baseline, which suffers severe degradation, with its F1-score falling to $48.89\% \pm 5.28\%$. CNN models lack sequential memory and are highly sensitive to weight divergence as local updates increase. Among the recurrent models, the proposed Adaptive-$\mu$ FL-LSTM achieves the highest F1-Score of $74.10\% \pm 0.64\%$, demonstrating a gain of $+16.69\%$ over its $E=1$ baseline. 

Standard FedAvg suffers from severe client drift under Non-IID data because client models optimize locally for $E=5$ epochs on highly disjoint datasets before communicating, causing global parameter aggregation to degrade. Fixed-$\mu$ FedProx ($\mu=0.001$) improves the F1-Score to $73.72\% \pm 0.60\%$, but it requires manual tuning and uses a static penalty. A static penalty coefficient is either too restrictive early in training (impeding local search) or too weak in later rounds (failing to prevent drift). By adjusting the regularization strength dynamically according to the client weight divergence, the Adaptive-$\mu$ mechanism restricts divergent local updates when weight divergence is high, and relaxes constraints as the model converges to allow personal learning flexibility.

The class-specific Recall metrics in Table \ref{tab:per_class} reveal that under extreme Non-IID distributions, minority attacks such as Blackhole and Flooding experience substantial Recall reductions due to severe local data scarcity, whereas Grayhole Recall increases by $33.90\%$, which may be attributed to the stochastic nature of Dirichlet partitioning, occasionally allocating a larger proportion of Grayhole samples to a subset of participating clients. This highlights that for practical IDS deployments, the proposed Adaptive-$\mu$ mechanism effectively balances local optimization flexibility and global model consistency, ensuring reliable attack detection without requiring manual coefficient calibration.
\section{Conclusion}
\label{sec:conclusion}
This paper presented an Adaptive Proximal Federated LSTM framework for intrusion detection in IoT wireless sensor networks under heterogeneous Non-IID data distributions. The proposed method combines Local SMOTE with a divergence-aware adaptive proximal regularization strategy that automatically adjusts the proximal coefficient during federated optimization. Experimental results on the WSN-DS dataset demonstrate that Local SMOTE effectively improves minority attack detection, while the proposed adaptive regularization mitigates client drift without introducing additional communication overhead. Compared with FedAvg and fixed-$\mu$ FedProx, the proposed framework consistently achieves the best performance, reaching an F1-Score of $ 74.10\%\pm0.64 $ for $K=10$ clients and $58.09\%\pm0.19$ for $K=50$ clients under severe Non-IID settings. This study was evaluated on a single WSN dataset under a synchronous federated learning setting. Future work will investigate the generalization of the proposed framework across diverse IoT security datasets, extend it to asynchronous federated optimization for dynamic edge environments, and incorporate privacy-enhancing techniques such as Differential Privacy to further strengthen the security and practicality of federated intrusion detection systems.
\backmatter
\nocite{*}
\section*{Declarations}
\textbf{Conflict of interest:} The author declares no conflicts of interest related to this research.

\bibliography{sn-bibliography}

\end{document}